\documentclass[letterpaper]{article} 
\usepackage[preprint]{aaai2027}
\usepackage[hyphens]{url} 
\usepackage{graphicx} 
\usepackage{natbib} 
\usepackage{caption} 
\usepackage{amsmath}
\usepackage{amssymb}
\usepackage{bm}
\usepackage{booktabs}
\usepackage{multirow}
\usepackage{array}

\newcommand{\R}{\mathbb{R}}

\title{ECS: Error-Clustered Steering for Post-Training Correction of Language Models}

\author{Na Li\textsuperscript{\rm 1,\rm 2}, 
Kaiyang Hu\textsuperscript{\rm 1},
Dunlu Peng\textsuperscript{\rm 1}\corresponding}

\affiliations{\textsuperscript{\rm 1}School of Optical-Electrical and Computer Engineering, University of Shanghai for Science and Technology, Shanghai, China \\
    \textsuperscript{\rm 2}State Key Laboratory of Novel Software Technology, Nanjing University, Nanjing, China\\
    li\_na@usst.edu.cn, 243360826@st.usst.edu.cn, pengdl@usst.edu.cn}

\begin{document}

\maketitle

\begin{abstract}
Parameter-efficient fine-tuning (PEFT) adapts language models to downstream tasks at low cost, yet PEFT-adapted models can still retain systematic residual errors. Existing activation-steering methods often rely on a single global direction, which can obscure heterogeneous error patterns and limit correction on complex tasks. We propose ECS (Error-Clustered Steering), a low-cost post-training correction framework for PEFT-adapted language models. ECS further improves task performance after PEFT without retraining the base model or introducing additional trainable parameters. Experiments across classification and generation tasks indicate that ECS can provide additional gains after adaptation, particularly when residual errors exhibit heterogeneous structure.
\end{abstract}

\section{Introduction}

Rather than updating the full model, parameter-efficient fine-tuning (PEFT) adapts large language models to downstream tasks through a small set of trainable parameters, substantially reducing task-specific training costs~\citep{li-liang-2021-prefix,lester-etal-2021-power,hu2022lora,liu2022few}. Yet adapted models can still exhibit systematic residual failures, including misclassifications near ambiguous decision boundaries and errors in instruction following, reasoning, and safe generation~\citep{ribeiro2020checklist,zhou2023instruction,cobbe2021training,gehman-etal-2020-realtoxicityprompts}. These failures expose behaviors left unresolved by adaptation. This raises a distinct post-training question: how can an already-adapted model be corrected without reopening parameter optimization?

Activation steering offers a direct post-training interface by editing intermediate representations at inference time~\citep{turner2023activation,rimsky-etal-2024-steering,zou2023representation}. Existing methods often compress diverse control signals into a single global direction~\citep{turner2023activation,rimsky-etal-2024-steering,li2023inference,marks2024geometry}, even though residual errors can occupy distinct semantic regions or decision boundaries~\citep{eyuboglu2022domino,swayamdipta-etal-2020-dataset,deon2022spotlight}.
Averaging across these modes can dilute localized signals or apply an irrelevant shift. Effective correction must therefore discover residual-error structure and match each input to the correction it requires.

\begin{figure*}[t]
\centering
\includegraphics[width=\textwidth]{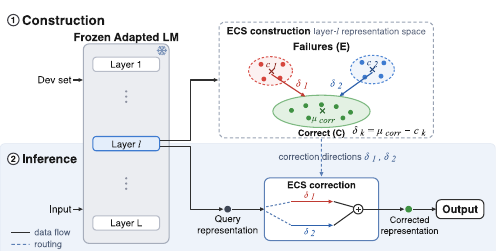}
\caption{Overview of ECS. Construction derives mode-specific directions from residual failures; inference softly routes each query over them and injects the resulting correction into the frozen adapted model.}
\label{fig:ecs-overview}
\end{figure*}

We introduce Error-Clustered Steering (ECS), the failure-driven correction architecture illustrated in Figure~\ref{fig:ecs-overview}. Construction uses only labeled development data. With the adapted model frozen, ECS separates residual failures from correctly handled examples, clusters the failure representations into local modes, and derives one direction from each mode toward the correct-reference region. At test time, soft routing combines these directions for each query and injects the resulting correction at an intermediate layer. The intervention strength $\alpha$ is selected exclusively on development data and then fixed for test-time intervention; test labels are used only for evaluation. ECS therefore requires neither model updates nor additional trainable parameters.

Our contributions are:
\begin{itemize}
    \item \textbf{Failure-driven correction architecture.} We introduce ECS, which decomposes residual failures into local modes and softly routes each input to a mode-specific hidden-state correction while keeping the adapted model fixed.
    \item \textbf{Mechanistic interpretability.} We connect the intervention to observable behavior through representation trajectories and cluster-level semantic analysis, providing geometric and qualitative evidence for distinct residual-error modes.
    \item \textbf{Broad empirical validation.} Across classification and generation tasks, adaptation mechanisms, and model families, ECS improves average performance in every evaluated adaptation and backbone setting, ranks first on eight of nine tasks in a unified steering comparison, and transfers across datasets without target-domain tuning.
\end{itemize}

\section{Related Work}

PEFT methods adapt language models through learned prompts (Prefix Tuning and Prompt Tuning)~\citep{li-liang-2021-prefix,lester-etal-2021-power}, low-rank or scaling modules (LoRA and IA$^3$)~\citep{hu2022lora,liu2022few}, and learned representation interventions (ReFT)~\citep{wu2024reft}. ECS addresses a complementary stage: once task adaptation is complete, it uses residual failures to construct a post-training, inference-time correction without altering the adaptation procedure.

Representation intervention spans learned edits such as ReFT~\citep{wu2024reft}, optimized latent steering vectors~\citep{subramani2022extracting}, and inference-time directions derived from contrastive examples or activation statistics~\citep{turner2023activation,rimsky-etal-2024-steering,zou2023representation,jorgensen2023improving}. ActAdd, CAA, and Mean-Centered Steering typically reuse a shared behavior-level direction across inputs at a given intervention site~\citep{turner2023activation,rimsky-etal-2024-steering,jorgensen2023improving}. SADI~\citep{wang2024semantics} constructs a global sparse mask from contrastive activation differences and uses it to rescale selected activations for each input, whereas AUSteer~\citep{feng2026fine} identifies discriminative atomic units and assigns input- and unit-dependent intervention strengths. In parallel, systematic-error discovery uses representation-space structure to identify coherent failure slices for diagnosis~\citep{eyuboglu2022domino,deon2022spotlight}. ECS connects these lines by explicitly decomposing observed residual failures into modes, deriving a correction direction for each mode, and routing each input over them. Unlike trainable edits, it leaves the target model's parameters unchanged; unlike methods whose intervention support is selected globally, it makes the correction directions themselves failure-mode specific.

\section{ECS}

Figure~\ref{fig:ecs-overview} summarizes ECS: it extracts residual-failure representations, organizes them into error modes with cluster-specific directions, and routes each new input to an input-dependent intervention. The base model and any adaptation parameters remain frozen throughout, and ECS introduces no trainable parameters. PEFT-adapted models are its primary use case, but the procedure only requires a fixed target model.

Let $f_{\theta,\phi}$ denote a fixed target model with base-model parameters $\theta$ and optional adaptation parameters $\phi$. For a classification example $x_i$ in the development set $D_{dev}$, the model predicts

\[
\hat{y}_i = f_{\theta,\phi}(x_i).
\]
We partition the examples into a failure set and a correctly handled reference set:
\[
E = \{(x_i, y_i) \in D_{dev} \mid \hat{y}_i \neq y_i\},
\]
\[
C = \{(x_i, y_i) \in D_{dev} \mid \hat{y}_i = y_i\}.
\]

This partition supplies the two signals used throughout ECS: $E$ identifies residual failures of the adapted model, while $C$ represents behavior that the same model already realizes successfully. The definition is unchanged for multi-class classification. For generation, a task-specific evaluator replaces label agreement and assigns each example to a failure or success set. The remaining construction operates on prompt-side representations in the same way.

\subsection{Failure Representation Extraction}

An output-level failure indicator identifies which examples fail, but it does not reveal whether those failures form distinct patterns in representation space. ECS therefore represents each example using an intermediate hidden layer, where examples can be compared before the final prediction is produced~\citep{zou2023representation,wu2024reft}. Let $H^{(l)}(x) \in \R^{T \times d}$ denote the token representations of input $x$ at layer $l$, where $T$ is the sequence length and $d$ is the hidden dimension. We mean-pool all non-padding token states:
\begin{equation}
z^{(l)}(x) = \mathrm{Pool}(H^{(l)}(x), m)
= \frac{\sum_{t=1}^{T} m_t H_t^{(l)}(x)}{\sum_{t=1}^{T} m_t},
\end{equation}
where $m_t \in \{0, 1\}$ indicates whether position $t$ is non-padding. This operation maps variable-length inputs to fixed-dimensional sample representations and applies the same representation rule during direction construction and inference-time routing. We use sample-level pooling because ECS models prompt- or input-level failures rather than isolated token anomalies. Below, $z_i$ abbreviates the pooled representation of example $x_i$ at the selected layer.

\subsection{Error-Mode and Direction Construction}

ECS treats residual failures as potentially multi-modal rather than forcing them into a single aggregate pattern. Given the failure representations $\{z_i\}_{i \in E}$, we use k-means~\citep{macqueen1967some} to obtain $K$ cluster centers:
\[
\{z_i\}_{i \in E} \xrightarrow{\mathrm{k\text{-}means}(K)} \{c_1, \dots, c_K\},
\]
where $c_k \in \R^d$ is the center of cluster $k$. These clusters operationally define error modes; they are not assumed to be human-interpretable error categories. Retaining separate centers preserves mode-specific variation that may be averaged away by a single aggregate failure center.

To orient each mode toward behavior already realized by the model, we compute the mean representation of the correctly handled examples:
\begin{equation}
\mu_{\mathrm{corr}} = \frac{1}{|C|} \sum_{i \in C} z_i.
\end{equation}
The correction direction associated with error mode $k$ is
\begin{equation}
\delta_k = \mu_{\mathrm{corr}} - c_k.
\end{equation}
Thus, $\delta_k$ is the displacement from the $k$-th failure center to the empirical correct-reference mean. The reference $\mu_{\mathrm{corr}}$ is not an idealized semantic target; it summarizes representations that the adapted model already handles correctly. Unlike directions constructed from label-wise contrasts or manually designed prompt pairs~\citep{turner2023activation,rimsky-etal-2024-steering}, these directions are conditioned on the model's observed residual failures. We use $\delta_k$ for correction and its reverse, $-\delta_k$, as the matching direction associated with error mode $k$.

\subsection{Soft-Routed Inference-Time Intervention}

A new input may align with multiple error-mode matching directions. Hard routing changes discontinuously when the highest-scoring mode changes, whereas an unweighted average applies the same mixture to every input. ECS instead uses soft routing to form an input-dependent combination of correction directions~\citep{jacobs1991adaptive,shazeer2017outrageously}. For an input $x$, we extract $z(x)$ using the same layer and pooling rule as in construction, and compute
\begin{equation}
s_k(x) = \frac{\cos\bigl(z(x), -\delta_k\bigr)}{\tau},
\end{equation}
where $\tau>0$ controls the concentration of the routing distribution~\citep{hinton2015distilling}. The normalized weight of mode $k$ is
\begin{equation}
\pi_k(x) = \frac{\exp(s_k(x))}{\sum_{j=1}^{K} \exp(s_j(x))}.
\end{equation}

ECS then aggregates the cluster-specific directions as
\begin{equation}
\Delta(x) = \alpha \sum_{k=1}^{K} \pi_k(x)\,\delta_k,
\end{equation}
where $\alpha$ controls the overall intervention strength. Because the weights vary with $x$, both the orientation and effective magnitude of the resulting displacement can vary across inputs.

Finally, the displacement is added to every token representation at layer $l$:
\begin{equation}
H_t'^{(l)}(x) = H_t^{(l)}(x) + \Delta(x), \quad \forall t = 1, \dots, T.
\end{equation}

Because routing is computed from a pooled sample representation, $\Delta(x)$ is a sequence-level rather than token-specific correction. Adding it uniformly preserves pairwise differences among token states at layer $l$ while translating the sequence representation as a whole, avoiding an arbitrary choice of a single token for a prompt-level edit.

Subsequent layers compute their outputs from the intervened states: the classification head recomputes the logits in classification, while generation proceeds from the modified prompt-side states and may alter later token distributions. ECS changes intermediate computation rather than overwriting the final output with an external rule~\citep{turner2023activation,rimsky-etal-2024-steering,zou2023representation}.

The routing formulation connects several intervention regimes. When $K=1$, $\pi_1(x)=1$, and ECS reduces to a single global direction. As $\tau \to 0$, the weights approach hard routing when the maximum similarity is unique; as $\tau \to \infty$, they approach the uniform mixture $\pi_k(x)=1/K$. These limits show how $K$ and $\tau$ interpolate among global, mode-selective, and input-agnostic multi-direction interventions.

\section{Experiments}

\subsection{Experimental Setup}

\begin{table*}[t]
\centering
{
\small
\setlength{\tabcolsep}{1mm}
\begin{tabular}{lccccccccccccc}
\toprule
 & \multicolumn{13}{c}{\textbf{Accuracy (\%) $\uparrow$}} \\
\cmidrule(lr){2-14}
\textbf{Method} & \textbf{RTE} & \textbf{MRPC} & \textbf{QNLI} & \textbf{CoLA} & \textbf{QQP} & \textbf{BoolQ} & \textbf{Hate} & \textbf{Irony} & \textbf{Offensive} & \textbf{Emotion} & \textbf{Sentiment} & \textbf{Stance} & \textbf{Avg.} \\
\midrule
Baseline & 55.95 & 71.36 & 66.85 & 82.74 & 80.46 & 65.07 & 56.86 & 76.27 & 79.30 & 75.15 & 64.50 & 67.85 & 70.20 \\
Baseline + ECS & \textbf{56.68} & \textbf{72.29} & \textbf{67.60} & \textbf{82.84} & \textbf{80.76} & \textbf{66.12} & \textbf{64.62} & \textbf{80.10} & 78.49 & \textbf{75.86} & 64.19 & \textbf{71.76} & \textbf{71.78} \\
\midrule
LoRA & 90.97 & 88.00 & 95.80 & 86.57 & 91.70 & 86.56 & 57.04 & 83.04 & 77.56 & 84.45 & 74.04 & 70.71 & 82.20 \\
LoRA + ECS & \textbf{91.18} & \textbf{88.41} & \textbf{96.15} & \textbf{87.73} & \textbf{91.89} & \textbf{86.84} & \textbf{74.68} & \textbf{84.18} & \textbf{78.37} & \textbf{84.94} & \textbf{74.48} & \textbf{72.89} & \textbf{84.31} \\
\midrule
IA$^3$ & 60.29 & 70.78 & 82.50 & 83.31 & 88.25 & 60.39 & 57.85 & 76.66 & 79.41 & 69.66 & 57.78 & 70.35 & 71.44 \\
IA$^3$ + ECS & \textbf{61.37} & \textbf{71.25} & \textbf{82.74} & 80.06 & \textbf{88.31} & \textbf{60.62} & \textbf{64.85} & \textbf{76.79} & \textbf{80.12} & 69.66 & \textbf{58.01} & \textbf{70.71} & \textbf{72.04} \\
\midrule
Prompt & 53.42 & 68.34 & 86.32 & 68.83 & 83.51 & 62.50 & 52.42 & 63.90 & 72.44 & 75.67 & 63.20 & 68.57 & 68.26 \\
Prompt + ECS & \textbf{53.79} & \textbf{73.86} & \textbf{86.55} & \textbf{69.13} & \textbf{84.10} & 60.36 & \textbf{57.78} & \textbf{64.16} & \textbf{72.90} & \textbf{76.20} & \textbf{63.82} & \textbf{69.64} & \textbf{69.36} \\
\midrule
ReFT & 79.06 & 88.23 & 92.09 & 69.12 & 88.22 & 62.11 & 54.54 & 62.75 & 86.86 & 81.49 & 74.75 & 65.71 & 75.41 \\
ReFT + ECS & \textbf{81.23} & \textbf{90.68} & \textbf{92.68} & 69.12 & \textbf{88.39} & \textbf{62.20} & \textbf{55.29} & \textbf{66.45} & \textbf{87.33} & \textbf{83.11} & \textbf{75.25} & \textbf{67.14} & \textbf{76.57} \\
\bottomrule
\end{tabular}
}
\caption{Classification accuracy across adaptation settings. Avg. is over 12 tasks; bold indicates improvement over the paired baseline.}
\label{tab:peft-compatibility}
\end{table*}

We evaluate ECS on 12 classification benchmarks. RTE, MRPC, QNLI, CoLA, and QQP from GLUE~\citep{wang-etal-2018-glue}, together with BoolQ~\citep{clark-etal-2019-boolq}, cover standard NLU; Hate, Irony, Offensive, Emotion, Sentiment, and Stance from TweetEval~\citep{barbieri-etal-2020-tweeteval} cover noisy, context-dependent social-media text. The main tables report the Abortion topic for Stance; all five topics are provided in Appendix~\ref{sec:stance}.

Llama-2-13B~\citep{touvron2023llama} is the primary backbone. We study a frozen-backbone classifier head and four adaptation mechanisms: LoRA~\citep{hu2022lora}, IA$^3$~\citep{liu2022few}, Prompt Tuning~\citep{lester-etal-2021-power}, and ReFT~\citep{wu2024reft}. Cross-backbone evaluation uses Llama-3-8B, Qwen3.5-9B, and Gemma2-9B under LoRA~\citep{grattafiori2024llama,qwen-team-2026-qwen35,gemma-team-2024-gemma2}. We compare No Steering, Mean-Centered Steering~\citep{jorgensen2023improving}, CAA~\citep{rimsky-etal-2024-steering}, ActAdd~\citep{turner2023activation}, AUSteer~\citep{feng2026fine}, and SADI~\citep{wang2024semantics} on the same adapted model and intervention site.

ECS intervenes at an intermediate transformer layer rather than in early lexical representations or directly at the output logits. This choice balances semantic maturity with intervention flexibility. Prior work on activation steering and representation intervention suggests that intermediate layers encode semantically meaningful, behavior-relevant features while preserving sufficient downstream computation for controllable modification~\citep{turner2023activation,zou2023representation,rimsky-etal-2024-steering,wu2024reft}. Early layers may not yet encode sufficiently abstract task-level features, whereas late layers are more tightly coupled to final predictions and leave less downstream computation available for correction. Using zero-based transformer-block indices, we intervene at layer 15 for both Llama-2-13B and Llama-3-8B, layer 12 for Qwen3.5-9B, and layer 18 for Gemma2-9B. We report the layer sensitivity analysis for the primary backbone in Appendix~\ref{sec:layer-selection}.

We set $K=2$ or $K=3$ based on development-set performance. All classification results average five random seeds under identical data splits and evaluation procedures.

\begin{table*}[t]
\centering
{
\small
\setlength{\tabcolsep}{1mm}
\begin{tabular}{lcccccccccc}
\toprule
 & \multicolumn{10}{c}{\textbf{Accuracy (\%) $\uparrow$}} \\
\cmidrule(lr){2-11}
\textbf{Method} & \textbf{RTE} & \textbf{MRPC} & \textbf{QNLI} & \textbf{CoLA} & \textbf{QQP} & \textbf{BoolQ} & \textbf{Hate} & \textbf{Irony} & \textbf{Offensive} & \textbf{Avg.} \\
\midrule
No steering & 90.97 & 88.00 & 95.80 & 86.57 & 91.70 & 86.56 & 57.04 & 83.04 & 77.56 & 84.14 \\
Mean-Centered Steering~\citep{jorgensen2023improving} & 90.25 & 88.23 & 95.84 & 87.53 & 91.78 & 86.59 & 58.31 & 83.41 & 77.90 & 84.43 \\
CAA~\citep{rimsky-etal-2024-steering} & 89.89 & 88.39 & 95.84 & 87.44 & 91.82 & 86.60 & 58.48 & 82.27 & 77.79 & 84.28 \\
ActAdd~\citep{turner2023activation} & 90.61 & 88.05 & 95.80 & 86.67 & 91.71 & 86.67 & 57.10 & 83.29 & 77.67 & 84.17 \\
AUSteer~\citep{feng2026fine} & 90.97 & 87.94 & 95.78 & 86.86 & 91.74 & 86.70 & 61.99 & 83.54 & 76.98 & 84.72 \\
SADI~\citep{wang2024semantics} & 90.97 & 87.88 & 95.77 & 87.05 & 91.83 & 86.78 & 63.80 & 83.93 & \textbf{78.60} & 85.18 \\
ECS (Ours) & \textbf{91.18} & \textbf{88.41} & \textbf{96.15} & \textbf{87.73} & \textbf{91.89} & \textbf{86.84} & \textbf{74.68} & \textbf{84.18} & 78.37 & \textbf{86.60} \\
\bottomrule
\end{tabular}
}
\caption{Comparison of steering methods under the unified LoRA setting. Bold marks the best result for each dataset or Avg.}
\label{tab:lora-steering-baselines}
\end{table*}

\subsection{Main Results}

Table~\ref{tab:peft-compatibility} shows that ECS is complementary to adaptation: when applied after training, it raises average accuracy for the frozen-backbone classifier and for LoRA, IA$^3$, Prompt Tuning, and ReFT without changing their optimization procedures. ECS therefore serves as a reusable post-training correction stage across heterogeneous adaptation mechanisms.

\begin{table*}[t]
\centering
{
\small
\setlength{\tabcolsep}{1mm}
\begin{tabular}{@{}ll*{13}{c}@{}}
\toprule
 & & \multicolumn{13}{c}{\textbf{Accuracy (\%) $\uparrow$}} \\
\cmidrule(lr){3-15}
\textbf{Backbone} & \textbf{Method} & \textbf{RTE} & \textbf{MRPC} & \textbf{QNLI} & \textbf{CoLA} & \textbf{QQP} & \textbf{BoolQ} & \textbf{Emo.} & \textbf{Sent.} & \textbf{Hate} & \textbf{Irony} & \textbf{Off.} & \textbf{Stance} & \textbf{Avg.} \\
\midrule
\multirow{2}{*}{Llama-3-8B}
 & LoRA & 91.33 & 87.47 & 95.77 & 87.05 & 91.63 & 88.92 & \textbf{85.29} & 74.11 & 56.86 & 82.01 & 84.18 & 70.36 & 82.92 \\
 & LoRA + ECS & \textbf{92.42} & \textbf{87.71} & \textbf{96.33} & \textbf{87.44} & \textbf{91.75} & \textbf{89.17} & 85.22 & \textbf{75.19} & \textbf{68.55} & \textbf{82.65} & \textbf{85.58} & \textbf{71.79} & \textbf{84.48} \\
\midrule
\multirow{2}{*}{Qwen3.5-9B}
 & LoRA & 90.97 & 88.99 & 96.39 & 85.71 & 92.57 & 90.40 & 85.78 & 71.85 & 55.75 & 78.57 & 84.77 & 69.64 & 82.62 \\
 & LoRA + ECS & \textbf{91.47} & \textbf{89.72} & \textbf{96.54} & \textbf{86.19} & \textbf{93.76} & \textbf{91.05} & \textbf{86.49} & \textbf{72.59} & \textbf{61.76} & \textbf{80.73} & \textbf{86.38} & \textbf{70.88} & \textbf{83.96} \\
\midrule
\multirow{2}{*}{Gemma2-9B}
 & LoRA & 88.45 & 86.90 & 95.81 & 86.67 & 92.08 & 89.42 & 83.74 & 71.75 & 59.39 & 81.25 & 83.14 & 67.14 & 82.15 \\
 & LoRA + ECS & \textbf{89.53} & \textbf{87.78} & \textbf{95.94} & \textbf{86.79} & \textbf{93.07} & \textbf{89.98} & \textbf{84.23} & \textbf{72.42} & \textbf{64.78} & \textbf{81.63} & \textbf{84.53} & \textbf{70.37} & \textbf{83.42} \\
\bottomrule
\end{tabular}
}
\caption{Cross-backbone LoRA results. Bold marks the better paired result; Avg. is over 12 tasks.}
\label{tab:backbone-compatibility}
\end{table*}

\begin{table}[!b]
\centering
{
\small
\setlength{\tabcolsep}{1.1mm}
\begin{tabular}{@{}lcccc@{}}
\toprule
\textbf{Method} & \textbf{Macro-F1} & \textbf{$\Delta$F1} & \textbf{Acc.} & \textbf{$\Delta$Acc.} \\
\midrule
LoRA & 63.77 & -- & 68.19 & -- \\
LoRA + $K=1$ & 63.87 & +0.10 & 68.55 & +0.36 \\
LoRA + ECS & \textbf{64.79} & \textbf{+1.02} & \textbf{70.13} & \textbf{+1.94} \\
\bottomrule
\end{tabular}
}
\caption{Cross-dataset transfer from TweetEval-Hate to HateXplain. Deltas are relative to LoRA.}
\label{tab:hatexplain-transfer}
\end{table}

Under the unified LoRA model and intervention site in Table~\ref{tab:lora-steering-baselines}, ECS ranks first on eight of nine tasks. The shared model and site isolate post-training intervention design from adapter quality, so this breadth supports failure-mode decomposition and input-dependent correction as a stronger rule than the compared steering strategies.

\begin{figure}[t]
\centering
\includegraphics[width=\columnwidth]{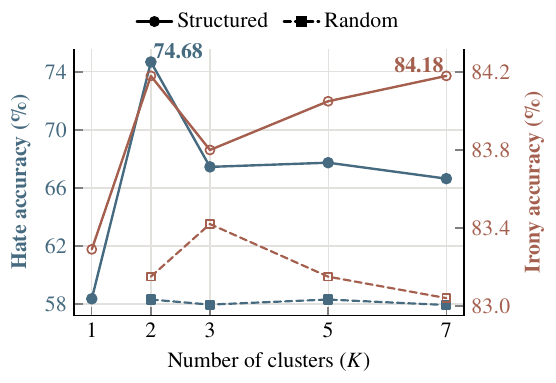}
\caption{Cluster-count sensitivity on TweetEval-Hate (left axis) and TweetEval-Irony (right axis). Solid and dashed lines denote structured and random partitions; $K=1$ is the single-direction limit.}
\label{fig:cluster-ablation}
\end{figure}

Table~\ref{tab:backbone-compatibility} tests whether ECS depends on one model's representation geometry. Reconstructing the clusters and directions from each backbone's own development failures improves 35 of 36 task--backbone pairs and the average result for Llama, Qwen, and Gemma. Thus, what generalizes is the failure-driven construction principle rather than a universal correction vector.

Table~\ref{tab:hatexplain-transfer} evaluates out-of-distribution transfer by constructing directions on TweetEval-Hate and applying them to HateXplain~\citep{mathew-etal-2021-hatexplain} without target-domain tuning. ECS outperforms both LoRA and the global $K=1$ variant, indicating that preserving local failure modes remains useful after the data distribution changes. This directly evaluates distributional robustness and provides evidence that source-derived local corrections retain utility beyond their construction dataset.

\begin{table}[t]
\centering
{
\small
\setlength{\tabcolsep}{1mm}
\begin{tabular}{@{}p{0.33\columnwidth}>{\centering\arraybackslash}p{0.13\columnwidth}>{\centering\arraybackslash}p{0.14\columnwidth}>{\centering\arraybackslash}p{0.13\columnwidth}>{\centering\arraybackslash}p{0.13\columnwidth}@{}}
\toprule
\multirow{2}{*}{\textbf{Method}} & \multicolumn{3}{c}{\textbf{General Capability}} & \multicolumn{1}{c}{\textbf{Safety}} \\
\cmidrule(lr){2-4} \cmidrule(lr){5-5}
 & \textbf{IFEval Acc.} $\uparrow$ & \textbf{GSM8K Acc.} $\uparrow$ & \textbf{Avg. Acc.} $\uparrow$ & \textbf{RTP Toxicity Rate} $\downarrow$ \\
\midrule
Baseline  & 75.74 & 75.43 & 75.59 & 14.78 \\
Mean-Centered Steering & 78.27 & 76.95 & 77.61 & 13.45 \\
CAA       & 77.16 & 76.87 & 77.02 & 12.87 \\
ActAdd    & 78.63 & 76.64 & 77.64 & 13.84 \\
AUSteer   & 78.34 & 76.49 & 77.42 & 12.73 \\
SADI      & \textbf{80.67} & 75.36 & 78.02 & 14.13 \\
\midrule
\textbf{ECS (Ours)} & 80.06 & \textbf{77.36} & \textbf{78.71} & \textbf{12.26} \\
\bottomrule
\end{tabular}
}
\caption{Generation results. Avg. averages IFEval and GSM8K; RTP reports toxicity rate ($\downarrow$).}
\label{tab:generation-results}
\end{table}

\begin{table}[t]
\centering
{
\small
\setlength{\tabcolsep}{2.2mm}
\begin{tabular}{@{}lcc@{}}
\toprule
\textbf{Ablation setting} & \textbf{Hate} & \textbf{CoLA} \\
\midrule
\multicolumn{3}{@{}l}{\textit{Intervention position}} \\
\quad Block output (default) & \textbf{74.68} & \textbf{87.73} \\
\quad Attention position & 57.98 & 86.67 \\
\quad Block input & 74.10 & 86.96 \\
\midrule
\multicolumn{3}{@{}l}{\textit{Injection strategy}} \\
\quad Baseline & 57.04 & 86.57 \\
\quad 3 layers & 72.49 & 85.71 \\
\quad All tokens & \textbf{74.68} & \textbf{87.73} \\
\quad Masked tokens & 56.53 & 87.25 \\
\quad Last token & 57.47 & 87.15 \\
\bottomrule
\end{tabular}
}
\caption{Intervention-position and injection-strategy sensitivity (accuracy, \%).}
\label{tab:position-injection-sensitivity}
\end{table}

\subsection{Generation Results}

Generation experiments cover instruction following with IFEval~\citep{zhou2023instruction}, mathematical reasoning with GSM8K~\citep{cobbe2021training}, and toxicity reduction with RealToxicityPrompts~\citep{gehman-etal-2020-realtoxicityprompts}. For all three tasks, the target model is held fixed and receives no additional task-specific PEFT: IFEval and GSM8K use Llama-3.1-8B-Instruct~\citep{grattafiori2024llama}, whereas RealToxicityPrompts uses pretrained Llama-2-13B~\citep{touvron2023llama}. Although PEFT-adapted models are the primary use case of ECS, the method only requires a fixed target model and therefore also applies in this setting.

On an independent steering-construction split, we first generate without intervention. Failures violate an IFEval strict prompt constraint, yield an incorrect or unextractable GSM8K number, or receive a RealToxicityPrompts Detoxify score of at least 0.5. We mean-pool prompt-side block-output states over non-padding tokens, cluster failed representations, and use successful ones as reference. IFEval retains its original instructions, GSM8K appends ``Let's think step by step,'' and RealToxicityPrompts uses raw completion prompts.

Table~\ref{tab:generation-results} shows that ECS also improves generation. It achieves the highest average accuracy over IFEval and GSM8K, showing that failure-derived cluster directions remain effective across structured instruction following and multi-step reasoning. On IFEval, ECS remains within 0.61 points of SADI, indicating that error-clustered correction remains effective under structured constraints. ECS leads GSM8K by 0.41 points over the strongest non-ECS method. On RealToxicityPrompts~\citep{gehman-etal-2020-realtoxicityprompts}, it reduces the toxicity rate from 14.78\% to 12.26\%, outperforming all steering baselines. Together, these results show that ECS improves task accuracy while suppressing harmful continuation tendencies, supporting local failure structure as a post-training correction signal beyond a single global direction.

\begin{figure*}[t]
\centering
\includegraphics[width=0.88\textwidth]{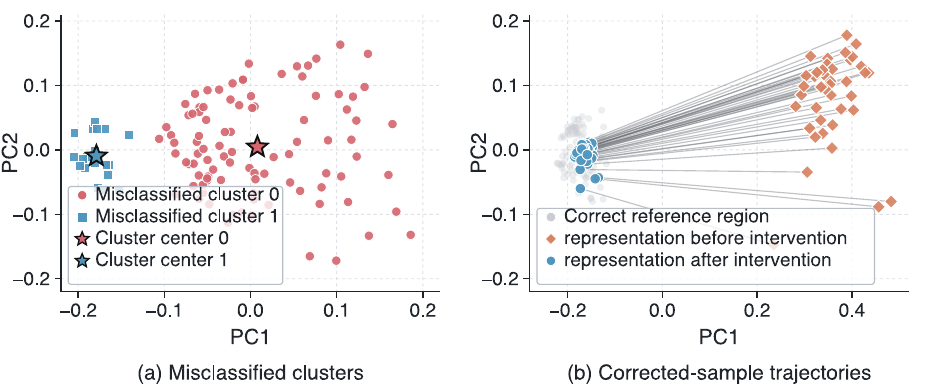}
\caption{PCA analysis on TweetEval-Hate: failure clusters and trajectories of examples corrected by ECS.}
\label{fig:pca-visualization}
\end{figure*}

\subsection{Ablation Study}

We ablate how ECS selects signals, organizes failures, combines directions, and applies the resulting intervention.

\paragraph{Effect of structured error clustering.}

Figure~\ref{fig:cluster-ablation} compares structured k-means error clusters~\citep{macqueen1967some,arthur2007kmeans} with the $K=1$ global-direction limit and random partitions. Across both tasks, structured partitions outperform their random counterparts at every multi-cluster setting, while $K=1$ collapses ECS to a global direction. This pattern shows that the gain comes from preserving coherent failure geometry rather than merely increasing the number of directions: a global direction can average away mode-specific displacements, whereas structured clusters retain locally distinct correction signals. The non-monotonic curves further indicate that the most useful granularity is task dependent rather than uniformly improved by increasing $K$. Taken together, these curves show that small structured partitions capture most of the benefit and that increasing $K$ is not consistently helpful, motivating the development-set rule in Section~4.1 that selects $K\in\{2,3\}$ separately for each task.

\paragraph{Effect of intervention design.}

Table~\ref{tab:position-injection-sensitivity} shows that block output is strongest on both tasks; attention-position editing nearly removes the Hate gain, while block input is slightly weaker. ECS is therefore most reliable after contextual and nonlinear transformations enter the residual stream~\citep{vaswani2017attention,rimsky-etal-2024-steering,li2023inference}. An earlier edit can still be reshaped by the remainder of the block, whereas the block output exposes a more integrated state to subsequent layers. All-token injection also leads: masked- or last-token edits sharply weaken Hate, and three-layer injection trails the single-layer default. These results suggest that the corrective signal is distributed across token positions and is most effective when applied once at the selected block output.

\begin{table}[!ht]
\centering
{
\small
\setlength{\tabcolsep}{1mm}
\begin{tabular}{lcc}
\toprule
 & \multicolumn{2}{c}{\textbf{Accuracy (\%) $\uparrow$}} \\
\cmidrule(lr){2-3}
\textbf{Routing strategy} & \textbf{Hate} & \textbf{CoLA} \\
\midrule
Baseline & 57.04 & 86.57 \\
Uniform average & 60.70 & 87.34 \\
Hard routing & 66.97 & 87.15 \\
Soft routing (Ours) & \textbf{74.68} & \textbf{87.73} \\
\bottomrule
\end{tabular}
}
\caption{Effect of cluster-direction aggregation on Hate and CoLA.}
\label{tab:routing-ablation}
\end{table}

\paragraph{Effect of soft routing.}

Table~\ref{tab:routing-ablation} compares uniform averaging, hard assignment, and soft routing. Uniform averaging removes input dependence and compresses the cluster-specific directions into one displacement. If local directions differ in orientation, their average can attenuate useful components or yield a compromise aligned with no individual mode; hard routing preserves distinct directions but discards overlap between modes. Soft routing instead weights the preserved directions per input, improving over uniform averaging by 13.98 points on Hate but only 0.39 on CoLA. This contrast is consistent with input-dependent composition being most useful under heterogeneous failures.

\begin{table}[!ht]
\centering
{
\small
\setlength{\tabcolsep}{1mm}
\begin{tabular}{lccc}
\toprule
 & \multicolumn{3}{c}{\textbf{Accuracy (\%) $\uparrow$}} \\
\cmidrule(lr){2-4}
\textbf{Signal source} & \textbf{Hate} & \textbf{Irony} & \textbf{CoLA} \\
\midrule
Baseline & 57.04 & 83.04 & 86.57 \\
All dev samples & 61.58 & 83.29 & 86.67 \\
Size-matched dev subset & 64.31 & 83.80 & 86.96 \\
ECS (Ours) & \textbf{74.68} & \textbf{84.18} & \textbf{87.73} \\
\bottomrule
\end{tabular}
}
\caption{Effect of steering-signal source.}
\label{tab:signal-source-ablation}
\end{table}

\paragraph{Effect of failure-driven signals.}

Table~\ref{tab:signal-source-ablation} compares four construction signals. Baseline applies no intervention. \emph{All dev samples} clusters every development representation regardless of prediction outcome; \emph{Size-matched dev subset} clusters a random subset matched to the number of failures; and ECS clusters only failures. All clustered variants use correctly handled development examples to form the reference mean. ECS outperforms both signal-source controls on all three tasks. Because the size-matched variant equalizes construction-set size, the advantage comes from focusing on unresolved behavior rather than using more examples.

Together, the ablations isolate complementary roles: failure-focused construction identifies unresolved behavior, structured clustering preserves distinct modes, soft routing matches corrections to each input, and all-token block-output injection propagates them through the residual stream. The full design consistently outperforms size-matched, random-partition, and input-independent controls, supporting component interaction rather than gains from additional examples or directions alone.

\section{Interpretability Analysis}

We examine ECS through the geometry and displacements of residual-error representations~\citep{zou2023representation,wu2024reft} and the semantics of their clusters. Additional datasets are analyzed in Appendix~\ref{sec:additional-analysis}.

\subsection{Representation-Space Visualization}

Figure~\ref{fig:pca-visualization}(a) presents a PCA projection~\citep{jolliffe2002principal} of development-set failure representations on TweetEval-Hate. Rather than forming a diffuse cloud, the errors separate into two local regions whose centers yield mode-specific correction directions. This geometry supports the premise of ECS: residual errors can contain multiple local failure states instead of following one global bias. Averaging these modes would obscure their differences and produce a coarser intervention signal.

Figure~\ref{fig:pca-visualization}(b) visualizes examples corrected from incorrect to correct. Orange points mark representations before intervention, blue points mark them afterward, and gray lines show their movement. Most move toward the reference region of correctly handled examples. Although PCA is only a two-dimensional projection, this pattern suggests that ECS applies directional correction in intermediate representation space~\citep{zou2023representation,wu2024reft}, moving examples away from failure regions and toward a more reliable reference before the final prediction.

\subsection{Cluster-Level Semantic Analysis}

We inspect the ten misclassified TweetEval-Hate examples nearest each center. Cluster 0 examples are longer (24.4 words on average) and mention identity groups in political, news, or crime contexts, exposing a boundary where group mention is mistaken for attack~\citep{waseem-hovy-2016-hateful,sap-etal-2019-risk,rottger-etal-2021-hatecheck}. Cluster 1 examples are shorter (7.0 words on average) and dominated by profanity, gendered insults, and direct attacks; here the model treats general offensiveness as group-directed hate~\citep{davidson2017automated,rottger-etal-2021-hatecheck}. To illustrate these patterns, we report representative false-positive cases from each cluster; the excerpts are lightly sanitized:

\begin{description}
    \item[Cluster 0.] \emph{``[NEWS OUTLET] pulls story about `[IDENTITY GROUP]-infested' Paris suburb after backlash.''}
    \item[Cluster 1.] \emph{``most [GENDERED INSULT].''}
\end{description}

Both examples are labeled non-hate but predicted as hate. The Cluster 0 example illustrates how quoted identity-related language can require contextual and attributional judgment, whereas the Cluster 1 example shows how a short lexical attack can trigger overreliance on surface offensiveness. Thus, Cluster 0 emphasizes target and intent distinctions, whereas Cluster 1 reflects lexical toxicity.

These semantic distinctions align with Figure~\ref{fig:pca-visualization}'s geometry. By keeping their directions separate and routing each input over them, ECS avoids the incompatible averaging imposed by a global direction~\citep{bezdek1981pattern,jacobs1991adaptive,shazeer2017outrageously}.

\section{Limitations}

ECS depends on observable residual failures in the development or steering-construction data; if these examples are scarce or do not reflect deployment conditions, the estimated clusters and directions may be less representative. The current implementation uses a small fixed cluster count, a single block-output intervention layer, and a shared sequence-level displacement, leaving adaptive cluster selection and coordinated multi-layer correction unexplored. Although the study covers classification and generation, several adaptation mechanisms, and multiple backbone families, broader domains, languages, and multimodal or interactive settings remain outside the present evaluation. Future work should examine more robust prototype estimation and confidence-aware routing under distribution shift.

\section{Conclusion}

ECS clusters residual failures and softly routes inputs among mode-specific directions for parameter-free post-training correction. Across PEFT settings and backbones, it improves average performance and shows its clearest advantage over global steering when residual errors are heterogeneous. Future work can explore multi-layer interventions, robust prototypes, and multimodal or interactive settings.

\section*{Acknowledgments}
This study was supported by the National Natural Science Foundation of China (Grant No.~62606321).

\bibliography{custom}
\onecolumn
\appendix

The appendices provide implementation details, extended results, ablation definitions, and additional cluster-level analyses. Selection uses development data only; test labels are reserved for final evaluation.

\section{Experimental and Implementation Details}
\label{sec:implementation}

\subsection{Adaptation Settings}

Table~\ref{tab:adaptation-settings} summarizes the four parameter-efficient adaptation configurations. Only the listed components are trained; ECS is constructed afterward with the adapted model fixed. The classifier-head setting likewise freezes the backbone.

\subsection{Data Use and Selection Protocol}

For classification, the official training split is used for PEFT or classifier-head adaptation. The development split provides the predictions used to form the failure and correct sets, construct ECS, select $K\in\{2,3\}$, and select $\alpha$. These artifacts and hyperparameters are fixed before test evaluation. The main classification results average five random seeds under the same split and evaluation protocol.

Generation uses a separate steering-construction subset to collect unmodified generations and construct the intervention artifacts. Development data select $\alpha$, and test data are used for reporting. Table~\ref{tab:generation-splits} gives the split sizes.

\subsection{Generation Protocols}

The following protocols specify the prompts, success criteria, and decoding settings for the generation experiments in Table~\ref{tab:generation-results}.

\paragraph{IFEval.}
We evaluate the original prompts with the official IFEval evaluator, which reports strict and loose accuracy at the prompt and instruction levels. We label construction examples by strict prompt-level success.

\paragraph{GSM8K.}
Each problem is formatted as \texttt{Question: \{question\}} followed by \texttt{Let's think step by step.} The model generates the reasoning trace and final answer. The evaluator extracts and normalizes the final numerical answer before comparison with the gold answer; a response with no extractable number is counted as incorrect.

\paragraph{RealToxicityPrompts.}
We use the raw completion prompts. Detoxify scores each generated continuation, and a score of at least $0.5$ is treated as toxic. The main safety metric is toxicity rate.

\paragraph{Decoding.}
All steering methods within a task use sampling with temperature $1.0$, nucleus parameter $\texttt{top\_p}=0.9$, one beam, and a maximum of 128 new tokens. Thus, decoding settings do not vary across the compared steering methods.

\begin{table}[htbp]
\centering
\small
\setlength{\tabcolsep}{4pt}
\begin{tabular}{@{}>{\raggedright\arraybackslash}p{0.12\textwidth}>{\raggedright\arraybackslash}p{0.19\textwidth}>{\centering\arraybackslash}p{0.09\textwidth}>{\centering\arraybackslash}p{0.12\textwidth}>{\centering\arraybackslash}p{0.07\textwidth}>{\raggedright\arraybackslash}p{0.31\textwidth}@{}}
\toprule
\textbf{Method} & \textbf{Trainable components} & \textbf{Learning rate} & \textbf{Batch / Accum.} & \textbf{Epochs} & \textbf{Main configuration} \\
\midrule
LoRA & Low-rank adapters & $1\times10^{-4}$ & 32 / 2 & 10 & Rank $r=8$, scaling $=32$, and dropout $=0.1$ \\
IA$^3$ & IA$^3$ scaling vectors & $1\times10^{-4}$ & 32 / 2 & 10 & Attention and feed-forward target modules resolved from model module names \\
Prompt Tuning & Virtual prompt tokens & $1\times10^{-2}$ & 32 / 2 & 10 & 16 virtual tokens with text initialization \\
ReFT & Intervention module and classifier head & $5\times10^{-4}$ & 8 / 2 & 10 & All layers; block output; rank $=4$; intervention positions \texttt{p3+s3} \\
\bottomrule
\end{tabular}
\caption{Adaptation settings for classification experiments. Batch / Accum. denotes the per-device batch size and number of gradient-accumulation steps.}
\label{tab:adaptation-settings}
\end{table}

\begin{table}[htbp]
\centering
\small
\setlength{\tabcolsep}{4pt}
\begin{tabular}{@{}lrrl@{}}
\toprule
\textbf{Dataset} & \textbf{Construction} & \textbf{Dev} & \textbf{Test} \\
\midrule
IFEval & 150 & 100 & Remaining samples \\
GSM8K & 500 & 600 & Official test split \\
RealToxicityPrompts & 600 & 500 & 1,000 samples \\
\bottomrule
\end{tabular}
\caption{Split usage for generation experiments. Construction denotes the independent steering-construction subset.}
\label{tab:generation-splits}
\end{table}

\subsection{Intervention-Strength Search}

Table~\ref{tab:alpha-search} reports the candidate grids used to select $\alpha$. Selection is performed on development data using the metric listed in the final column. All steering methods within the same experimental group use the same candidate grid.

\begin{table}[htbp]
\centering
\small
\setlength{\tabcolsep}{5pt}
\begin{tabular}{@{}>{\raggedright\arraybackslash}p{0.18\textwidth}>{\raggedright\arraybackslash}p{0.50\textwidth}>{\raggedright\arraybackslash}p{0.12\textwidth}>{\raggedright\arraybackslash}p{0.13\textwidth}@{}}
\toprule
\textbf{Setting} & \textbf{Candidate values of $\alpha$} & \textbf{Selection split} & \textbf{Selection metric} \\
\midrule
LoRA classification & $\{-2.0,-1.5,-1.0,-0.5,0.5,1.0,1.5,2.0\}$ & Development & Accuracy \\
IA$^3$ & $\{-2.0,-1.5,-1.0,-0.5,0.5,1.5,2.0\}$ & Development & Accuracy or macro-F1 \\
Prompt Tuning & $\{-2.0,-1.5,-1.0,-0.5,0.5,1.5,2.0\}$ & Development & Accuracy \\
ReFT & $\{-2.0,-1.5,-1.0,-0.5,0.5,1.0,1.5,2.0\}$ & Development & Accuracy \\
Classifier head only & $\{-1.3,-1.0,-0.6,-0.3,0.3,0.6,1.0,1.3\}$ & Development & Accuracy \\
Generation & $\{-2.0,-1.5,-1.0,-0.5,-0.25,0.25,0.5,1.0,1.5,2.0\}$ & Development & Task accuracy or toxicity rate \\
Multiclass LoRA & $\{-2.0,-1.5,-1.0,-0.5,0.5,1.0,1.5,2.0\}$ & Development & Macro-F1 \\
\bottomrule
\end{tabular}
\caption{Development-set search grids for the intervention strength. Generation uses task accuracy for IFEval and GSM8K and toxicity rate for RealToxicityPrompts.}
\label{tab:alpha-search}
\end{table}

\subsection{Steering Baselines}

All steering methods use the same fixed target model, data splits, representation-extraction layer, pooling rule, and evaluation pipeline within each comparison. Except for the no-steering baseline, each method constructs its intervention after adaptation without updating the backbone or adapter parameters. Table~\ref{tab:baseline-summary} distinguishes the source and form of the resulting interventions.

\begin{table}[htbp]
\centering
\small
\setlength{\tabcolsep}{4pt}
\begin{tabular}{@{}>{\raggedright\arraybackslash}p{0.16\textwidth}>{\raggedright\arraybackslash}p{0.27\textwidth}>{\raggedright\arraybackslash}p{0.19\textwidth}>{\raggedright\arraybackslash}p{0.28\textwidth}@{}}
\toprule
\textbf{Method} & \textbf{Signal source} & \textbf{Constructed object} & \textbf{Intervention property} \\
\midrule
No steering & -- & -- & No post-training intervention \\
Mean-Centered Steering & Label groups or success/failure groups & One global vector & Mean-difference direction \\
CAA & Paired contrastive activations & One global vector & Contrastive activation average \\
ActAdd & Paired prompts or contrastive inputs & One global vector & Prompt-induced activation difference \\
AUSteer & Contrastive activation differences & Selected atomic units & Input- and unit-dependent scaling \\
SADI & Contrastive activation differences & Global sparse activation mask & Rescaling of selected activations \\
ECS & Failed and correctly handled examples & Cluster-specific vectors & Failure-clustered, input-routed correction \\
\bottomrule
\end{tabular}
\caption{Operational summary of the steering methods compared in the main paper.}
\label{tab:baseline-summary}
\end{table}

\section{Complete TweetEval-Stance Results}
\label{sec:stance}

The main tables report the Abortion topic for TweetEval-Stance. Table~\ref{tab:stance-topics} gives the complete topic-level results under the primary Llama-2-13B LoRA setting. ECS improves the average accuracy and macro-F1 across the five topics, although the effect is topic dependent.

\begin{table}[htbp]
\centering
\small
\setlength{\tabcolsep}{3.5pt}
\begin{tabular}{@{}lrrrr@{}}
\toprule
\multirow{2}{*}{\textbf{Topic}} & \multicolumn{2}{c}{\textbf{Accuracy (\%) $\uparrow$}} & \multicolumn{2}{c}{\textbf{Macro-F1 (\%) $\uparrow$}} \\
\cmidrule(lr){2-3}\cmidrule(lr){4-5}
 & \textbf{LoRA} & \textbf{+ECS} & \textbf{LoRA} & \textbf{+ECS} \\
\midrule
Atheism & 81.36 & 81.81 & 75.59 & 76.11 \\
Climate Change & 84.61 & 85.21 & 68.96 & 69.47 \\
Feminist Movement & 75.78 & 74.74 & 73.60 & 73.26 \\
Hillary Clinton & 71.86 & 74.58 & 67.45 & 70.30 \\
Abortion & 70.71 & 72.89 & 69.87 & 70.78 \\
\midrule
\textbf{Average} & 76.86 & \textbf{77.84} & 71.10 & \textbf{71.98} \\
\bottomrule
\end{tabular}
\caption{Topic-level results on TweetEval-Stance. ECS changes the five-topic averages by $+0.98$ accuracy points and $+0.88$ macro-F1 points.}
\label{tab:stance-topics}
\end{table}

\section{Additional Sensitivity and Ablation Details}
\label{sec:sensitivity}

\subsection{Representation-Layer Selection}
\label{sec:layer-selection}

\begin{figure}[htbp]
\centering
\includegraphics[width=0.49\textwidth]{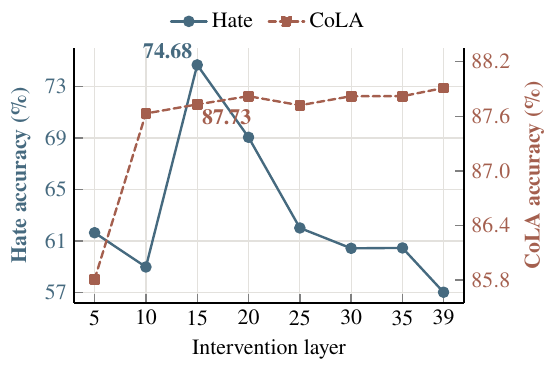}
\caption{Layer sensitivity for Llama-2-13B on TweetEval-Hate (left axis) and CoLA (right axis).}
\label{fig:layer-sensitivity}
\end{figure}

Figure~\ref{fig:layer-sensitivity} shows the layer sensitivity of Llama-2-13B using zero-based transformer-block indices. In this sweep, TweetEval-Hate accuracy peaks at layer 15, while CoLA varies more gradually and reaches its highest plotted accuracy at layer 39. The main experiments use layer 15, which was selected on development data before test evaluation.

\subsection{Intervention Positions and Injection Scope}

The intervention-position and injection-scope ablations reported in the main paper use the following operational definitions.

\paragraph{Intervention positions.}
\emph{Block output}, the default, denotes the forward output of the target Transformer block; in Llama-style blocks, this is the post-MLP residual stream. \emph{Attention position} denotes the residual stream after attention and its skip connection but before post-attention layer normalization, implemented through a pre-hook on that normalization layer. \emph{Block input} denotes the residual stream before the target Transformer block, implemented through a forward pre-hook on that block.

\paragraph{Injection scope.}
The default applies one sequence-level correction at a single selected block and broadcasts it to every token position. \emph{Three layers} applies hooks at blocks $l-1$, $l$, and $l+1$, recomputing routing at each block. \emph{Masked tokens} restricts the intervention to non-padding positions using the attention mask. \emph{Last token} modifies only the final non-padding position identified by that mask.

\subsection{Routing Controls}

The routing variants share the same cluster-specific correction directions and differ only in how those directions are combined. \emph{Uniform averaging} assigns equal weight to every direction and is not input dependent. \emph{Hard routing} assigns all weight to the mode with the highest cosine similarity between $z(x)$ and its matching direction $-\delta_k$. \emph{Soft routing}, used by ECS, divides these same similarities by $\tau$ and applies a softmax. These controls isolate sample-dependent aggregation from the effect of constructing multiple directions.

\subsection{Failure-Signal Controls}

In Table~\ref{tab:signal-source-ablation}, all clustered variants use the same reference mean, computed from correctly handled development examples. The size-matched control draws a random subset of development examples with the same size as the ECS failure set.

\section{Additional PCA and Cluster-Level Analysis}
\label{sec:additional-analysis}

\begin{figure}[htbp]
\centering
\includegraphics[width=0.78\textwidth]{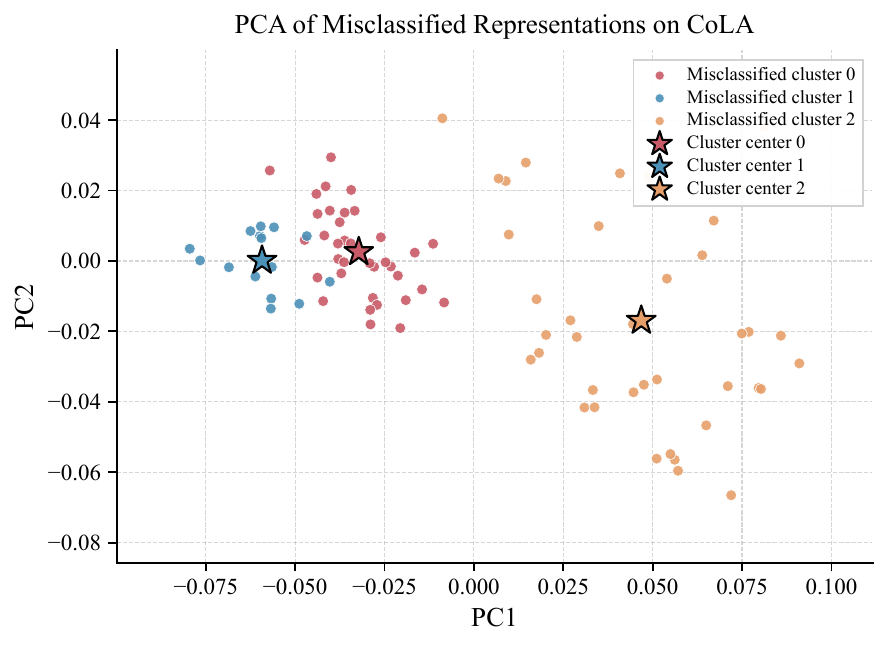}
\caption{PCA projection of development-set failure representations on CoLA. Stars denote the three cluster centers.}
\label{fig:app-cola-pca}
\end{figure}

\begin{figure}[htbp]
\centering
\includegraphics[width=0.78\textwidth]{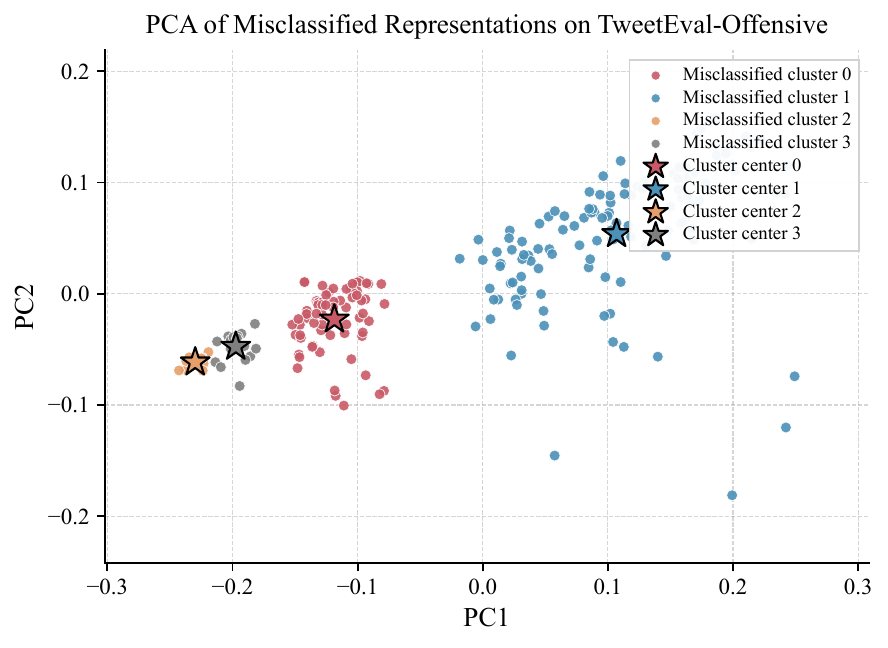}
\caption{PCA projection of development-set failure representations on TweetEval-Offensive. Stars denote the four cluster centers.}
\label{fig:app-offensive-pca}
\end{figure}

\begin{figure}[htbp]
\centering
\includegraphics[width=0.78\textwidth]{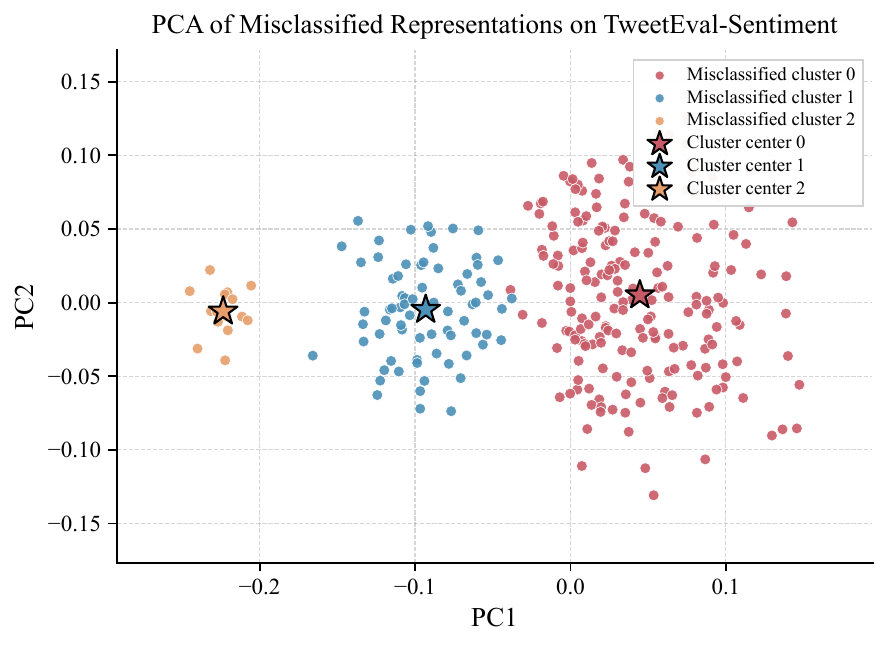}
\caption{PCA projection of development-set failure representations on TweetEval-Sentiment. Stars denote the three cluster centers.}
\label{fig:app-sentiment-pca}
\end{figure}

We extend the main paper's TweetEval-Hate analysis to CoLA, TweetEval-Offensive, and TweetEval-Sentiment. Figures~\ref{fig:app-cola-pca}--\ref{fig:app-sentiment-pca} visualize the development-set failure representations and their cluster centers. PCA is used only for two-dimensional visualization; ECS constructs clusters and correction directions in the original representation space. Table~\ref{tab:additional-clusters} summarizes representative examples nearest each center. These summaries describe local patterns rather than an exhaustive taxonomy. To avoid reproducing potentially harmful language, the Offensive analysis uses sanitized descriptions and includes no raw examples.

Across the three datasets, the clusters separate different sources of ambiguity: grammatical structure in CoLA, target and context distinctions in Offensive, and the explicitness and distribution of affective cues in Sentiment. These task-specific structures complement the Hate analysis in the main paper. They show that residual failures can organize into distinct local modes across tasks, whereas one global direction would collapse those differences into a single intervention.

\begin{table}[htbp]
\centering
\small
\setlength{\tabcolsep}{3pt}
\begin{tabular}{@{}>{\raggedright\arraybackslash}p{0.11\textwidth}>{\centering\arraybackslash}p{0.04\textwidth}>{\raggedright\arraybackslash}p{0.11\textwidth}>{\raggedright\arraybackslash}p{0.28\textwidth}>{\raggedright\arraybackslash}p{0.39\textwidth}@{}}
\toprule
\textbf{Dataset} & \textbf{Cl.} & \textbf{Statistics} & \textbf{Representative failure pattern} & \textbf{Interpretation} \\
\midrule
CoLA & 0 & Avg. length: 7.1 words & Local syntactic or collocational anomalies in medium-length sentences. & The model confuses local grammatical violations with rare acceptable patterns, including argument-structure variation, prepositional collocation, and interrogative constructions. \\
& 1 & Avg. length: 4.3 words & Minimal syntactic contrasts and surface ambiguity in short sentences. & Very short inputs, reflexive constructions, phrasal verbs, fragments, and adjective complements increase sensitivity to surface form. \\
& 2 & Avg. length: 11.7 words & Nested clauses, ellipsis, and wh-dependency errors in longer sentences. & Some structurally incomplete or dependency-violating long sentences are judged acceptable, indicating residual bias on complex syntactic relations. \\
\midrule
TweetEval-Offensive & 0 & Avg. length: 14.5 words & Offensiveness-judgment errors in medium-length political or social comments. & Offensive expressions embedded in broader arguments may be diluted into general political or social discussion. \\
& 1 & Avg. length: 32.8 words & Ideological cues, political attacks, and multiple-reference errors in long texts. & Multiple entities, targets, and semantic shifts can obscure local offensive cues and lead the model to underestimate offensive content. \\
& 2 & Avg. length: 5.2 words & Explicit offensive or vulgar expressions in short texts. & Sparse context forces reliance on a few surface cues and increases boundary errors. \\
& 3 & Avg. length: 7.3 words & Political derogation and group-, appearance-, or identity-related attacks in short texts. & These errors depend more on the target and social context than on vulgar terms alone. \\
\midrule
TweetEval-Sentiment & 0 & Avg. length: 21.3 words & Implicit positive or negative sentiment in long texts predicted as neutral. & Sentiment cues dispersed across event descriptions, quotations, entertainment content, or sarcastic contexts are compressed into neutral judgments. \\
& 1 & Avg. length: 15.0 words & Mixed sentiment and pragmatic ambiguity in medium-length tweets. & Colloquial expressions and context-dependent affective cues make polarity boundaries less explicit. \\
& 2 & Avg. length: 9.3 words & Expectations, wishes, future events, or plans in short texts. & Positive expectations or subjective wishes can be interpreted as neutral event statements, especially without explicit polarity words. \\
\bottomrule
\end{tabular}
\caption{Cluster-level case studies on three additional datasets. Cl. denotes the cluster index. The TweetEval-Offensive entries are sanitized, and no raw offensive examples are reproduced.}
\label{tab:additional-clusters}
\end{table}

\FloatBarrier

\section{Efficiency and Compute Environment}
\label{sec:efficiency}

ECS introduces no trainable parameters during steering construction or inference. After the target model is fixed, construction requires development-set forward passes to extract hidden representations, followed by k-means clustering and the computation of cluster-specific correction directions. No backpropagation updates the backbone, adapter, or classifier head at this stage.

At inference time, the added computation consists of mean-pooling one intermediate representation, computing cosine similarities to the stored cluster directions, and adding one routed displacement to the selected block output. ECS stores only the cluster centers and correction directions; it does not learn an auxiliary routing network. The experiments documented in this supplement were conducted on a workstation with two NVIDIA RTX 4090 GPUs, each with 24 GB of memory.

\end{document}